\documentclass[10pt,twocolumn]{article}

\usepackage[letterpaper,margin=0.72in,columnsep=0.24in]{geometry}
\usepackage{amsmath,amssymb}
\usepackage{booktabs}
\usepackage{array}
\usepackage{graphicx}
\usepackage{float}
\usepackage{xcolor}
\usepackage{microtype}
\usepackage{url}
\definecolor{CrossRefBlue}{HTML}{174F85}
\definecolor{ReferenceGreen}{HTML}{14604A}
\usepackage[colorlinks=true,linkcolor=CrossRefBlue,citecolor=ReferenceGreen,
    urlcolor=ReferenceGreen,pdfborder={0 0 0}]{hyperref}
\newcommand{\paperref}[2]{\mbox{\hyperref[#2]{#1~\ref*{#2}}}}
\newcommand{\panelref}[2]{\mbox{\hyperref[#1]{Figure~\ref*{#1}(#2)}}}
\newcommand{\equationref}[1]{\mbox{\hyperref[#1]{Eq.~(\ref*{#1})}}}
\newcommand{\method}{PGC-IR}
\newcolumntype{L}[1]{>{\raggedright\arraybackslash}p{#1}}

\title{Physics-Guided Parameter-Efficient Visible-to-Infrared Image
Translation with Dual Inference Calibration}

\author{Jingqi Hou$^{1}$ \qquad Yongjian Deng$^{2,*}$\\[0.5em]
{\small $^{1}$College of Computer Science, Beijing University of Technology, Beijing, China}\\
{\small $^{2}$College of Artificial Intelligence, Nankai University, Tianjin, China}\\[0.4em]
{\small \href{mailto:lcstate@emails.bjut.edu.cn}{\texttt{lcstate@emails.bjut.edu.cn}}}\\
{\small \href{mailto:yjdengty@foxmail.com}{\texttt{yjdengty@foxmail.com}}}\\[0.2em]
{\small $^{*}$Corresponding author}}

\hypersetup{
    pdfauthor={Jingqi Hou and Yongjian Deng},
    pdftitle={Physics-Guided Parameter-Efficient Visible-to-Infrared Image Translation with Dual Inference Calibration}
}

\date{}

\begin{document}

\maketitle

\begin{abstract}
Adapting a large RGB-to-infrared generator to multiple domains
can duplicate model weights, while differences in image brightness
can obscure errors in scene structure. We introduce \method{}, a
physics-guided controller for infrared translation. A frozen thermal
decomposition network (NTeV) supervises a ControlNet-XS branch on
a shared, frozen SDXL backbone. Each domain adds 20.18M trainable
parameters and 77.3 MiB of weights. We select guidance on validation
pairs, then fit an affine correction to the decoded intensities.
On KAIST, this correction alone raises PSNR from 12.28 to 20.52 dB.
On FLIR, it changes PSNR by less than 0.02 dB. Among the methods
compared, \method{} achieves the lowest FID on FLIR (57.51, raw;
889 test pairs) and KAIST (49.50, calibrated; 2,000 test pairs).
PID leads on KAIST in PSNR, SSIM, and LPIPS. Among FLIR objects
detected in both real modalities, a frozen detector recovers
77.42\% of large objects but only 9.18\% of small ones in raw
translations. This scale gap shows why distributional similarity
and object recovery warrant separate evaluation.
\end{abstract}

\section{Introduction}
\label{sec:introduction}

Visible-to-infrared translation offers a way to reuse RGB collections
where thermal imagery is scarce. Yet fine-tuning a model such as
SDXL \cite{sdxl} for each thermal domain duplicates a large generator
across datasets that share roads, buildings, and vehicles.

Diffusion and flow models support thermal synthesis
\cite{ddpm,thermalgen,diffv2ir}. V2IR-CnLDM \cite{v2ircnldm} uses ControlNet
\cite{controlnet} to guide spatial structure with RGB features.
PID \cite{pid} uses a learned decomposition of infrared intensity
to supervise thermal appearance. We test whether this supervision
helps when only a narrow conditioning branch is trainable.

Pixel error can fall even when local detail is lost. Adjusting gain
and offset can match the brightness of a road surface without
restoring a missing bicycle wheel. We therefore measure how much
error intensity correction removes and which objects remain detectable
after translation.

In \method{} (\paperref{Figure}{fig:overview}), a frozen NTeV teacher
supervises the image decoded from one denoising step. We route
this supervision through the frozen backbone to the ControlNet-XS
branch \cite{controlnetxs}, then isolate its effect by training
matched controllers with and without the physical losses. At
inference, we select classifier-free guidance (CFG) on validation
pairs and fit an affine intensity mapping at that scale. Comparing
each output before and after correction separates the effect of
intensity matching from that of generation.

Our contributions are:
\begin{itemize}
    \item \textbf{Physics-guided controller adaptation.}
    We adapt 20.18M parameters on a single 48 GiB GPU. In a controlled
    FLIR ablation with 755 training pairs and 1,890 updates per
    condition, NTeV improves raw PSNR by 0.44 dB and reduces LPIPS
    by 0.0185 on 89 test pairs
    (\paperref{Tables}{tab:resource} and~\ref{tab:ntev}).
    \item \textbf{Domain-specific inference calibration.}
    Validation favors CFG 1 on FLIR and CFG 2 on KAIST
    (\paperref{Figure}{fig:cfgsweep}). Intensity correction accounts for
    an 8.24 dB gain on KAIST. Exchanging the two domains' mappings
    reduces PSNR on both (\paperref{Tables}{tab:fulltest} and~\ref{tab:crosscal}).
    \item \textbf{Object recovery by size and visibility.}
    We group annotated FLIR objects by size and by their detection
    in real RGB and IR. Among objects detected in both, recovery
    in raw translations ranges from 9.18\% for small objects to
    77.42\% for large ones (\paperref{Table}{tab:visibility}).
\end{itemize}

\begin{figure*}[t]
    \centering
    \includegraphics[width=\textwidth]{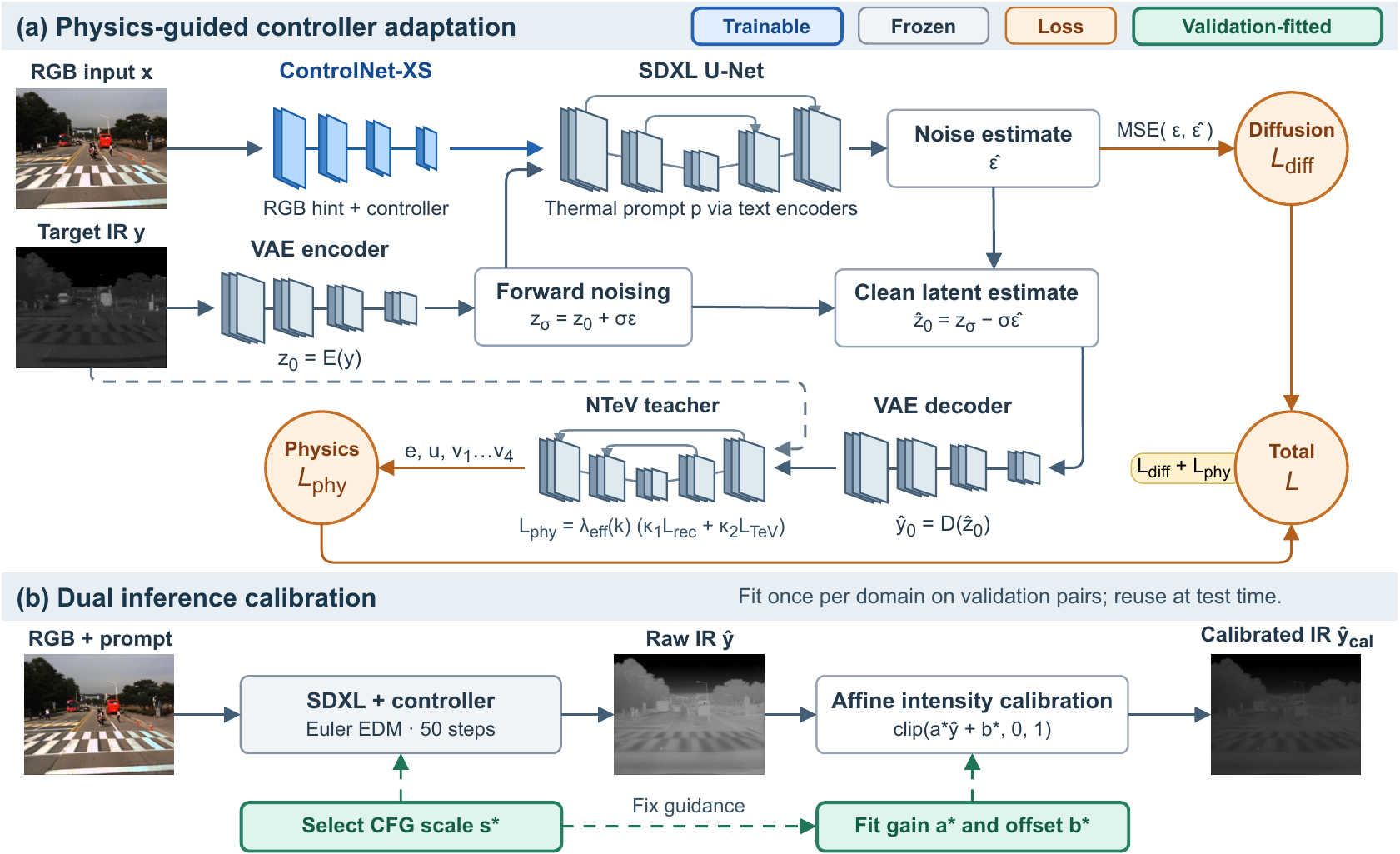}
    \caption{Overview of \method. One KAIST test scene illustrates the paired
    inputs in (a) and the effect of calibration in (b).
    (a) We train only the ControlNet-XS branch,
    RGB hint encoder and injection adapters. The noise $\epsilon$ added to
    the target latent also serves as the prediction target. The noise MSE
    equals the weighted clean-latent loss used in training. A frozen NTeV
    teacher processes both IR images every fourth step, with
    $\lambda_{\mathrm{eff}}(k)=I(k)r(k)\lambda_{\mathrm{phy}}$ accounting
    for the interval and warm-up. (b) For FLIR and KAIST separately, we
    select the guidance scale on validation pairs, then fit an affine
    intensity correction at that scale. All three parameters stay fixed
    at test time.}
    \label{fig:overview}
\end{figure*}

\section{Related Work}
\label{sec:related}

\subsection{Spatial Detail in Thermal Synthesis}

A paired RGB image provides spatial detail, but the contrast of a
visible edge need not carry over to infrared. Paired translators such
as the adversarial Pix2Pix model \cite{pix2pix} and the compact
transformer IRFormer \cite{irformer} learn the mapping directly from
image pairs. Recent generative methods differ in how they use scene
information. ThermalGen separates style in a flow-based generator
\cite{thermalgen}, while ThermalDiffusion studies conditional synthesis
for autonomous navigation \cite{thermaldiffusion}. F-ViTA supplies masks
and labels from foundation models \cite{fvita}, and DiffV2IR combines
vision-language conditioning with progressive learning \cite{diffv2ir}.

Other methods target spatial detail explicitly. The released TransFM
implementation couples latent flow matching with caption conditioning
and high-frequency wavelet guidance \cite{transfm}. DFSMamba uses
wavelet features with direction-adaptive state-space processing and
supervision from a frozen infrared feature extractor \cite{dfsmamba}.
Both draw on structure available in the input. In contrast, AV2T-Gen
uses additional observations to guide aerial vehicle synthesis
\cite{av2tgen}. Environmental records inform its prompts, and temporal
observations supply vehicle-state information for semantic and mask
conditioning. Its Instruct-Pix2Pix pipeline trains the denoising U-Net
and an embedding-fusion MLP with latent, edge, and perceptual losses.
We study the single-frame setting in which the RGB image is the only
scene-specific input and the text prompt stays fixed.

\subsection{Adapting a Shared Diffusion Model}

Latent diffusion reduces the spatial cost of denoising. The choice of
which weights to update determines the additional state needed for
each thermal domain. ControlNet trains a copy of network blocks for
spatial conditioning, whereas ControlNet-XS exchanges features with
the backbone through a narrower stream \cite{controlnet,controlnetxs}.
V2IR-CnLDM \cite{v2ircnldm} uses ControlNet to condition a pretrained
diffusion model on visible images and trains a detector on synthetic
thermal data. We build on this spatial conditioning strategy but
restrict adaptation to the narrow ControlNet-XS stream, its RGB
encoder, and the projections that connect it to SDXL.

PID \cite{pid} uses TeVNet ($\mathcal{N}_{\mathrm{TeV}}$, denoted
NTeV) to derive reconstruction and feature-matching losses for
infrared synthesis. We retain both losses and change which parameters
receive their gradients. Comparing controllers trained from the same
initialization with and without these losses measures their joint
contribution under a fixed adaptation budget.

\subsection{Inference Control and Evaluation}

Classifier-free guidance (CFG) changes the balance between conditional
and unconditional predictions during sampling \cite{cfg}. CM-Diff also
intervenes during sampling. Alongside bidirectional training, direction
labels, and cross-modality feature control, its Statistical Constraint
Inference uses target histograms and channel statistics to constrain
the reverse process \cite{cmdiff}. In \method{}, CFG acts during
denoising, while a fixed affine mapping acts on the decoded image.
This separation lets us compare intensity correction on identical
samples.

Eker et al.\ train vehicle detectors on synthetic IR for unseen UAV
domains \cite{unseenuav}. Following the distinction in AV2T-Gen
\cite{av2tgen}, we instead train the detector on real IR and test
it on generated images. This protocol measures which objects remain
detectable after translation.

\section{Method}
\label{sec:method}

\subsection{Overview}

The SDXL denoiser, VAE, and text encoders are shared across domains.
We pretrain the controller with the diffusion objective alone.
During adaptation, the latent diffusion loss and the image-space
NTeV loss share one clean latent estimate
(\panelref{fig:overview}{a}). Inference uses the adapted controller
without the teacher. We fix the validation-selected guidance scale
and intensity mapping for each FLIR and KAIST test run
(\panelref{fig:overview}{b}) and report raw outputs for CAMEL.

\subsection{Problem Formulation}

Let $x\in[0,1]^{H\times W\times3}$ be a visible image of height $H$ and
width $W$, $y$ its paired infrared image, and $p$ a fixed thermal-domain
prompt. We train $G(x,p)$ to reproduce the infrared appearance of the
scene while preserving structure observable in $x$. The target $y$
contains normalized intensities, not absolute temperatures. We repeat
its single channel three times for the VAE and teacher. Paired IR
provides supervision during training and a reference for validation.
At test time, the generator receives only $x$ and $p$.

\subsection{Controller-Only Adaptation}

\paragraph{Spatial conditioning.}
The RGB-hint encoder feeds the narrow stream of ControlNet-XS
\cite{controlnetxs}. Its channel ratio of 0.05 specifies a width of
5\% relative to the corresponding backbone channels. Zero-initialized
projections connect the streams. In cross-stream, encoder-double mode,
the controller injects residuals into the encoder, bottleneck, and
decoder of the SDXL denoiser. We map both RGB hints and VAE inputs to
$[-1,1]$.

The controller, hint encoder, and injection projections together form
$\theta_c$, the 20,177,984 parameters that the optimizer updates.
The frozen weights $\theta_0$ include the SDXL denoiser, VAE, and
CLIP/OpenCLIP text encoders. Gradients still propagate through frozen
operations to their inputs wherever needed to update $\theta_c$.

We initialize KAIST adaptation from the FLIR controller and switch to
a KAIST teacher. The NTeV ON/OFF ablation instead starts both runs
from the same diffusion-only pretrained controller to isolate the
change in supervision.

\paragraph{From a noisy latent to a clean estimate.}
We encode the paired target as $z_0=E(y)$. The encoder $E$ and decoder
$D$ include the image normalization and corresponding latent scaling
operations (scale 0.13025). We draw a noise level $\sigma>0$ from the
1,000-level legacy DDPM discretization and independent Gaussian noise
$\epsilon\sim\mathcal{N}(0,I)$. The noisy latent is
\begin{equation}
    z_\sigma=z_0+\sigma\epsilon.
\end{equation}
The denoiser scales its input by
$c_{\mathrm{in}}(\sigma)=(1+\sigma^2)^{-1/2}$ and looks up the
discrete embedding for $\sigma$. Given the RGB hint and prompt, the
network predicts the noise $\hat\epsilon$. Subtracting the predicted
noise at the sampled scale gives the clean estimate:
\begin{equation}
    \hat z_0=z_\sigma-\sigma\hat\epsilon,
    \qquad
    \hat\epsilon=\epsilon_{\theta_0,\theta_c}
       (c_{\mathrm{in}}z_\sigma,\sigma,p,x).
    \label{eq:cleanlatent}
\end{equation}
To weight noise levels consistently, we divide the squared latent
error by $\sigma^2$ and average over the $d$ latent elements per sample:
\begin{equation}
    \mathcal{L}_{\mathrm{diff}}
    =\mathbb{E}_{\sigma,\epsilon}
    \left[\frac{\sigma^{-2}}{d}
          \left\|\hat z_0-z_0\right\|_2^2\right].
    \label{eq:ldiff}
\end{equation}
Since $\hat z_0-z_0=\sigma(\epsilon-\hat\epsilon)$, this loss equals
the mean squared noise prediction error in \panelref{fig:overview}{a}.
The same $\hat z_0$ supplies the physical loss, so a training update
requires no 50-step sampling trajectory.

\subsection{Frozen NTeV Physical Supervision}

\paragraph{Supervision in image space.}
The diffusion loss penalizes latent error without directly comparing
the thermal components of the predicted and target images. We reuse
the clean estimate from the same denoising step, decode
$\hat y_0=D(\hat z_0)$, and apply the NTeV
decomposition from PID \cite{pid} to both $\hat y_0$ and $y$.
We map both images to $[0,1]$ and clamp their values to
$[\delta,1-\delta]$ with $\delta=10^{-6}$. A single domain-specific
teacher $T_\phi$, a U-Net with a ResNet-18 encoder, processes both
images in evaluation mode. We detach the target response but
backpropagate through the prediction branch of $T_\phi$ and $D$ to
the controller.

\paragraph{Intensity reconstruction and feature matching.}
For input $I$, the PID reconstruction used in
\texttt{TeVloss(vnums=4)} takes the six-channel response
\begin{equation}
    T_\phi(I)=(e_I,u_I,v_{I,1},v_{I,2},v_{I,3},v_{I,4}).
\end{equation}
Here $e_I$ is a sigmoid-bounded emissivity proxy and $u_I$ a
nonnegative self-emission proxy. The remaining four channels weight
the contribution of the surrounding scene at each pixel $q$.
We divide the channel-mean image $\bar I$ into a $2\times2$ grid
and denote the mean intensity of cell $j$ by $\beta_j(I)$.
The unconstrained coefficients $v_{I,j}(q)$ combine these cell means
into an environmental term $A_I(q)$. The reconstruction $R_I(q)$
mixes this term with self-emission:
\begin{align}
    A_I(q)&=\sum_{j=1}^{4}\beta_j(I)v_{I,j}(q),\\
    R_I(q)&=e_I(q)u_I(q)+(1-e_I(q))A_I(q).
    \label{eq:ntevreconstruction}
\end{align}
The teacher outputs are learned proxies for image formation, not
measurements of material emissivity or temperature.

The reconstruction loss tests whether this decomposition reproduces
the generated intensity. A second loss compares all six channels
with the teacher response to the real IR target:
\begin{align}
    \mathcal{L}_{\mathrm{rec}}
      &=\frac{1}{HW}\sum_q
        \big(R_{\hat y_0}(q)-\overline{\hat y_0}(q)\big)^2,\\
    \mathcal{L}_{\mathrm{TeV}}
      &=\frac{\|T_\phi(\hat y_0)-\operatorname{sg}[T_\phi(y)]\|_2^2}
              {6HW}.
    \label{eq:teacherlosses}
\end{align}
The stop-gradient operator $\operatorname{sg}$ keeps the target
response fixed. Thus $\mathcal{L}_{\mathrm{rec}}$ depends only on the
prediction, whereas $\mathcal{L}_{\mathrm{TeV}}$ uses the paired image.

\paragraph{Scheduling the physical loss.}
Decoding and teacher evaluation add work to each supervised step.
We therefore evaluate the physical branch in FP32 every
$q_{\mathrm{phy}}=4$ steps, starting at step $k_0$.
The gate $I(k)$ equals one when $k\geq k_0$ and
$k\bmod q_{\mathrm{phy}}=0$, and zero otherwise.
For a warm-up of $K_w>0$ steps, the loss weight increases according to
\begin{equation}
    r(k)=\min\!\left(1,\max\!\left(0,\frac{k-k_0}{K_w}\right)\right).
\end{equation}
With warm-up disabled, $r(k)=1$ from $k_0$ onward.
Combining the gate and ramp gives
\begin{equation}
    \mathcal{L}_{\mathrm{phy}}
    =I(k)r(k)\lambda_{\mathrm{phy}}
    \left(\kappa_1\mathcal{L}_{\mathrm{rec}}+
          \kappa_2\mathcal{L}_{\mathrm{TeV}}\right).
    \label{eq:lphy}
\end{equation}
We apply no interval multiplier. The objective at step $k$ is
\begin{equation}
    \mathcal{L}=\mathcal{L}_{\mathrm{diff}}+\mathcal{L}_{\mathrm{phy}}.
\end{equation}
Only $\theta_c$ changes; $\theta_0$ and $\phi$ remain fixed.
The final configurations set $\kappa_1=\kappa_2=20$ and use
$\lambda_{\mathrm{phy}}=0.008$ for FLIR and $0.018$ for KAIST.
The FLIR ablation enables the physical branch at step 200 with
an 800-step warm-up (\paperref{Table}{tab:ntev}).

\subsection{Dual Inference Calibration}
\label{sec:calibration}

Guidance changes the denoising trajectory, so we select its scale
before fitting the intensity mapping to the sampler's outputs.

\paragraph{Guidance during sampling.}
Let $F_p$ and $F_{\varnothing}$ denote the clean latent estimates
under the thermal prompt and an empty prompt, respectively.
Both branches receive the same RGB hint and SDXL size and crop
metadata. At each step, CFG combines the two estimates as
\begin{equation}
    F_s=F_{\varnothing}+s(F_p-F_{\varnothing}).
    \label{eq:cfg}
\end{equation}
At $s=1$ the sampler uses $F_p$ directly. Larger values extrapolate
along the difference between the two text conditions. We run Euler
EDM sampling for 50 steps with the backbone and controller fixed.

For each domain we sample evenly spaced pairs from the sorted
validation filenames. For FLIR and KAIST separately, we rank guidance scales
$\mathcal{S}=\{1,2,3,5,7.5\}$ on 20 validation pairs. We rerank
the top two scales on 100 validation pairs. At each stage, with
$\mathcal{S}$ restricted to the current candidates, we choose
\begin{equation}
    s^*=\arg\min_{s\in\mathcal{S}}
    \left(r_{\mathrm{PSNR}}(s)+r_{\mathrm{SSIM}}(s)+
    r_{\mathrm{LPIPS}}(s)\right).
\end{equation}
Higher PSNR and SSIM and lower LPIPS receive better (smaller) ranks.
We break ties by higher PSNR and then lower LPIPS. We record FID
but omit it from the ranking because its estimate is unstable on
these small subsets.

\paragraph{Intensity correction after sampling.}
At the chosen $s^*$, let $\hat y$ denote the raw decoded image.
We alternate 200 evenly spaced validation pairs per domain between
a 100-pair fitting set and a disjoint 100-pair diagnostic holdout.
Both sets reuse some validation images from guidance selection.
We pool pixels across the fitting set and minimize squared error
between $a\hat y+b$ and $y$ subject to $a\geq 0$. The fitted slope
and intercept are
\begin{equation}
    a^*=\max\!\left(0,\frac{\operatorname{Cov}(\hat y,y)}
                                  {\operatorname{Var}(\hat y)}\right),
    \quad b^*=\bar y-a^*\overline{\hat y}.
    \label{eq:affine}
\end{equation}
Bars denote pooled means. At test time we apply
$\hat y_{\mathrm{cal}}=\operatorname{clip}(a^*\hat y+b^*,0,1)$
to every image in the domain. For neighboring pixels $p$ and $q$
whose mapped values lie strictly between 0 and 1,
\begin{equation}
    \hat y_{\mathrm{cal}}(p)-\hat y_{\mathrm{cal}}(q)
    =a^*\bigl(\hat y(p)-\hat y(q)\bigr).
    \label{eq:contrast}
\end{equation}
A positive gain preserves the sign of local contrast, while clipping
can flatten it. Equal input intensities remain equal, so the mapping
cannot recover an edge missing from a uniform region. The fitted
coefficients describe image intensities rather than sensor physics.

\section{Experimental Setup}
\label{sec:setup}

\subsection{Datasets and Evaluation Splits}

We compare all available methods on the same 889 FLIR \cite{flir}
and 2,000 KAIST \cite{kaist}
test pairs (\paperref{Table}{tab:data}). These counts refer to complete test
splits within our benchmark. FLIR pools pairs with the filename
prefixes \texttt{FLIR\_} and \texttt{FLIR\_v1\_}. We use FLIR-v1
for the latter group when reporting detection results.
The KAIST split holds out random frames
from set00--set05. Nearby frames can share scene content across splits,
so this protocol measures performance on held-out frames rather than
unseen sequences such as set06--set11. We report CAMEL \cite{camel} separately.

We match RGB and IR images by filename and check every split for
missing counterparts. For each split we also check readability and
dimensions on up to 128 deterministically chosen pairs. FLIR and KAIST
images measure $512\times640$ and the sampled CAMEL images measure
$256\times336$ (height $\times$ width). File matching preserves the
registration provided by the datasets. We fit no additional geometric
correction at test time.

\begin{table}[t]
    \centering
    \caption{Paired images in each benchmark split.}
    \label{tab:data}
    \small
    \begin{tabular}{lrrr}
        \toprule
        Dataset & Train & Validation & Test \\
        \midrule
        FLIR  & 7,546  & 443   & 889 \\
        KAIST & 20,000 & 1,000 & 2,000 \\
        CAMEL & 2,000  & 200   & 100 \\
        \bottomrule
    \end{tabular}
\end{table}

\subsection{Pretraining and Adaptation}
\label{sec:weights}

\paragraph{Shared initialization.}
We initialize the backbone from SDXL-base 1.0
(\texttt{sd\_xl\_base\_1.0.safetensors}), including the pretrained VAE
and CLIP/OpenCLIP encoders, and initialize a new ControlNet-XS controller.
The pretraining corpus draws on the same dataset families as V2IR-CnLDM
\cite{v2ircnldm}: KAIST, FLIR-ADAS, and FMB \cite{fmb}. Our corpus contains
60,282 pairs compared with the 63,778 reported by V2IR-CnLDM. We use
51,240 pairs for training and 9,042 for validation (approximately
85\%/15\%).

We pretrain with the diffusion objective alone at $256\times320$,
using batches of eight and a base learning rate of approximately
$10^{-5}$. We select \texttt{epoch21\_pretrained.ckpt} based on
validation loss, validation PSNR, and training progress. Shared
pretraining took approximately 32 GPU-hours on one RTX 4090 with
48 GB of platform-reported memory.

\paragraph{Domain adaptation.}
\paperref{Table}{tab:lineage} traces the weights used for each evaluation.
We use the domain-specific TeVNet checkpoints released by the
PID authors \cite{pid} and freeze both teachers:
\texttt{flir-tevnet.pth} and \texttt{kaist-tevnet.pth}. The KAIST run
inherits the adapted FLIR controller. By contrast, the two FLIR
ablation runs start from the same diffusion-only checkpoint, so their
comparison isolates the effect of enabling the physical objective.

\begin{table*}[t]
    \centering
    \caption{Initialization and checkpoint lineage.  The frozen SDXL backbone
    is shared throughout.}
    \label{tab:lineage}
    \small
    \setlength{\tabcolsep}{4pt}
    \begin{tabular}{L{0.15\textwidth}L{0.30\textwidth}L{0.46\textwidth}}
        \toprule
        Stage & Controller initialization & Retained state and selection \\
        \midrule
        Shared pretraining & Newly initialized ControlNet-XS with pretrained SDXL & Epoch 21; validation loss, PSNR, and training progress; no NTeV in this stage \\
        FLIR adaptation & Shared pretrained controller, continued across FLIR training sessions & Epoch 16; final checkpoint, with validation disabled in the last epoch \\
        KAIST adaptation & Final FLIR controller (epoch 16) & Epoch 15 (zero-based index 14), step 150,000; selected by validation loss \\
        Low-data ON / OFF & Same original shared pretrained controller for both branches & Five subset epochs per branch; prespecified final endpoint, one training run per condition \\
        \bottomrule
    \end{tabular}
\end{table*}

FLIR adaptation continued for two epochs after epoch 14. We refer
to the final checkpoint as epoch 16 across sessions, since the
local counters restarted. For CAMEL we report the epoch-20
evaluation. We retain the weight identifiers, configuration
hashes, and evaluation inputs for each run. Each compact checkpoint
stores the controller weights directly and loads alongside the shared
backbone.

\subsection{Optimization and Image Geometry}
\label{sec:implementation}

AdamW updates only the controller parameters. We use a ControlNet-XS
channel ratio of 0.05 with cross-stream exchange and encoder-doubling
guidance. Both final configurations use a base learning rate of
$10^{-6}$ and disable text dropout (\paperref{Table}{tab:adaptsettings}).
The training environment uses PyTorch 2.1.2+cu121, CUDA 12.1, and
Lightning 2.0.1. We use mixed FP16 precision except for the FP32
physical branch. The resource measurements use 20 data-loader workers
for FLIR, 16 for KAIST, and 12 for the low-data ablation.

\begin{table*}[t]
    \centering
    \caption{Shared pretraining and final controller training configurations.
    Sizes are height
    $\times$ width; $k_0/K_w$ gives the physical start/warm-up steps.
    Paired spatial transforms are separated in \paperref{Table}{tab:geometry}.
    Physical terms use $\kappa_1=\kappa_2=20$ and interval four when enabled.
    Adaptation rows give the final-session settings.}
    \label{tab:adaptsettings}
    \small
    \begin{tabular}{llrrrr}
        \toprule
        Run & Training size & Batch & Base LR & $\lambda_{\mathrm{phy}}$ & $k_0/K_w$ \\
        \midrule
        Shared pretraining & $256\times320$ & 8 & $\approx10^{-5}$ & 0 & -- \\
        FLIR final & $352\times448$ & 2 & $10^{-6}$ & 0.008 & $0/1$ \\
        KAIST final & $320\times384$ & 2 & $10^{-6}$ & 0.018 & $200/800$ \\
        Low-data ON & $352\times448$ & 2 & $2\times10^{-6}$ & 0.008 & $200/800$ \\
        Low-data OFF & $352\times448$ & 2 & $2\times10^{-6}$ & 0 & -- \\
        \bottomrule
    \end{tabular}
\end{table*}

\begin{table*}[t]
    \centering
    \caption{Paired geometry for training and full-test evaluation.
    All sizes are height $\times$ width.  RGB and IR receive the same crop
    and resize. The table covers the listed adaptation and evaluation runs.}
    \label{tab:geometry}
    \small
    \setlength{\tabcolsep}{4pt}
    \begin{tabular}{L{0.15\textwidth}L{0.12\textwidth}L{0.29\textwidth}L{0.12\textwidth}L{0.22\textwidth}}
        \toprule
        Run & Source size & Paired transform & Output size & Spatial effect \\
        \midrule
        FLIR final training & $512\times640$ & Direct bicubic resize; no center crop & $352\times448$ & Full field; aspect ratio changes \\
        KAIST final training & $512\times640$ & Center crop to the target aspect ratio, then bicubic resize & $320\times384$ & Cropped field; aspect matched before resize \\
        Low-data ON / OFF & $512\times640$ & Identical center crop and bicubic resize in both branches & $352\times448$ & Cropped field; same paired geometry \\
        FLIR / KAIST full test & $512\times640$ & Bicubic resize; no crop, padding, or learned warp & $384\times480$ & Full field; aspect ratio preserved \\
        \bottomrule
    \end{tabular}
\end{table*}

We apply identical spatial transforms to each RGB image and its IR
target (\paperref{Table}{tab:geometry}). Direct resizing retains the full
field of view for FLIR training but changes the aspect ratio. KAIST
training and both ablation runs use a paired center crop before
resizing. At full-test resolution, FLIR and KAIST retain the source
aspect ratio and field of view. SDXL receives the original size,
target size, and crop offset, which is $(0,0)$ at full test. CAMEL
uses a separate $256\times320$ evaluation.

RGB hints and VAE targets use $[-1,1]$ during training. The physical
branch maps its inputs to $[0,1]$ (\paperref{Section}{sec:method}), the
range also used for paired image metrics. We repeat single-channel IR
across three channels for both model and metric inputs.

\subsection{Budgets and Model Selection}
\label{sec:selection}

\paragraph{Cost accounting.}
We count GPU-hours as elapsed hours times the number of allocated
GPUs, including time waiting for inputs. \paperref{Table}{tab:costscope}
separates the shared pretraining cost from the incremental cost of
each adaptation. With 51,240 pairs and a batch size of eight, each
pretraining epoch contains $6{,}405$ batches. Over 21 epochs this
gives $134{,}505$ updates at one update per batch and 1,076,040
training-pair presentations.

The final batch size of two gives 3,773 updates per FLIR epoch and
10,000 per KAIST epoch. The approximate FLIR total in
\paperref{Table}{tab:costscope} comes from logs across training sessions,
not from multiplying the final batch count by the epoch number.
Steady-state step timings on the RTX 3090 give
28.16 training-only GPU-hours across the FLIR sessions and 41.21
for KAIST. The recorded KAIST run took 47.30 GPU-hours end to end.
Both KAIST times start from the inherited FLIR weights. The
incremental costs exclude SDXL pretraining, teacher training,
discarded pilots, and detector training. Each ON/OFF run covers
five subset epochs of 378 batches, or 1,890 updates
(\paperref{Section}{sec:ntevablation}).

\begin{table*}[t]
    \centering
    \caption{Training budgets and cost-accounting boundaries. GPU-hours are
    elapsed hours multiplied by the number of allocated GPUs.}
    \label{tab:costscope}
    \small
    \setlength{\tabcolsep}{4pt}
    \begin{tabular}{L{0.15\textwidth}L{0.18\textwidth}L{0.22\textwidth}L{0.36\textwidth}}
        \toprule
        Stage & Optimizer updates & Reported GPU-hours & Basis and accounting boundary \\
        \midrule
        Shared pretraining & 134,505 & $\approx32$ & Shared-stage total on one RTX 4090 \\
        FLIR adaptation chain & $\approx98{,}098$ & 28.16 & Training only across FLIR training sessions \\
        KAIST adaptation & 150,000 & 41.21; 47.30 & Training only and end-to-end, respectively; excludes shared pretraining and FLIR adaptation \\
        Low-data ON / OFF & 1,890 per condition & Not separately reported & One fixed-budget training run per branch; no GPU-hour total is inferred from the main-domain timing windows \\
        \bottomrule
    \end{tabular}
\end{table*}

\paragraph{Checkpoint selection.}
Following exploratory checkpoint comparisons, we use the final
epoch-16 FLIR controller and the epoch-15 KAIST controller selected
by validation loss (\paperref{Table}{tab:lineage}). We select CFG and fit
the affine mapping separately on validation data
(\paperref{Section}{sec:calibration}). Before the full test, we fix the
checkpoint, prompt, geometry, CFG, seed, and affine coefficients.

\subsection{Baseline Models and Inputs}
\label{sec:baselineprotocol}

\paragraph{Locally trained models.}
We train Pix2Pix from scratch at batch size one for 8 FLIR epochs
(60,368 updates) and 3 KAIST epochs (60,000 updates). PSNR on the
full validation split selects epoch 2, step 15,092 for FLIR and
epoch 3, step 60,000 for KAIST. IRFormer trains on KAIST for
12 epochs at batch size four. PSNR on 1,000 validation pairs
selects epoch 12. Although both KAIST models receive 60,000 updates,
IRFormer sees 240,000 training examples and Pix2Pix sees 60,000.
These schedules use our paired splits and differ in compute budget.

\paragraph{Official checkpoints.}
We evaluate the released PID, F-ViTA, and DiffV2IR weights on our
splits without retraining. PID uses the FLIR and KAIST $c=M$
checkpoints with 200-step DDIM sampling, $\eta=0$, and seed 23.
F-ViTA uses 100 steps, text guidance 7.5, and image guidance 1.5.
Our compatibility patch uses SAM ViT-B for its segmentation pipeline.
DiffV2IR uses 100 steps, seed 23, text guidance 7.5, image guidance
1.5, and segmentation guidance 1.5 with the union of SAM ViT-B masks.
Both methods derive auxiliary inputs from RGB and use their own text
pipelines. We evaluate DiffV2IR only on FLIR because we lacked
an official KAIST checkpoint.

\paragraph{Spatial alignment.}
For Pix2Pix, we resize the $512\times640$ pair to $410\times512$,
pad to $512\times512$, and remove the padding from the prediction.
IRFormer trains at $256\times320$ and runs at $384\times480$
during testing. PID and F-ViTA produce $384\times480$ images
directly. DiffV2IR produces $384\times448$ images, which require
resizing to the common scoring geometry.

\subsection{Inference and Evaluation Metrics}
\label{sec:metrics}

For \method{}, we use the prompt
``a thermal infrared image of an urban scene'' and an empty negative
prompt. We run 50 Euler EDM steps with seed 23 and batch size four
on FLIR and KAIST. Validation selects CFG 1 for FLIR and 2 for
KAIST, replacing the training-preview settings of 3 and 1,
respectively. CAMEL remains exploratory because CFG 1 was chosen
on an earlier 20-image test subset.

\paragraph{Paired and distributional metrics.}
We use TorchMetrics 1.8.1 with data range 1 for PSNR and SSIM,
VGG-LPIPS with \texttt{normalize=True} \cite{lpips}, and
Inception-2048 FID \cite{fid}. PSNR uses the accumulated squared
error before the logarithm, so it differs from a mean of per-image
dB scores. FID uses rounded 8-bit images. We compare FID within
each evaluation population because sample count affects the estimate.

\paragraph{Scoring paths.}
We compute PSNR, SSIM, and LPIPS for \method{} on clipped floating-point
tensors before encoding. The baseline evaluator reloads the saved
8-bit outputs and their targets as RGB and uses bicubic interpolation
to score them at $384\times480$. All methods share the same filenames
and IR references within each domain.

\begin{table*}[t]
    \centering
    \caption{Evaluation settings for the \method{} full-test runs. Sizes are
    height $\times$ width. FLIR and KAIST report both raw and calibrated
    outputs. CAMEL reports raw outputs only.}
    \label{tab:repro-fulltest}
    \small
    \begin{tabular}{llrlrl}
        \toprule
        Domain & Checkpoint & Test pairs & Size & CFG & Affine $(a,b)$ \\
        \midrule
        FLIR & Epoch 16 (final) & 889 & $384\times480$ & 1 &
            $(1.0135970232,\,0.0045727421)$ \\
        KAIST & Epoch 15, step 150,000 & 2,000 & $384\times480$ & 2 &
            $(0.4251275403,\,0.0049557298)$ \\
        CAMEL & Epoch 20 & 100 & $256\times320$ & 1 & --- \\
        \bottomrule
    \end{tabular}
\end{table*}

\paperref{Table}{tab:repro-fulltest} records the settings used to generate
the full-test outputs. We sort RGB filenames, match each image to its
IR target, and retain the ordered manifest with the scores. We restore
each controller with its shared backbone (\paperref{Section}{sec:weights})
and sample in manifest order. The raw and calibrated versions share
one generation; the latter uses the fixed validation mapping.

The seven V2IR studies we reviewed differ in test images, geometry,
metric implementations, or sampling settings. We therefore evaluate
the baselines on our splits rather than importing published scores.

\section{Results}
\label{sec:results}

\subsection{Full-Test Comparison with Baselines}
\label{sec:baseline}

\paperref{Table}{tab:baselinefull} compares the methods on matched test
pairs using the scoring paths in \paperref{Section}{sec:metrics}.

\begin{table*}[!t]
    \centering
    \caption{Full-test comparison on FLIR and KAIST. $N$ is the number of
    paired test images per method. Bold marks the best score in each
    domain. Only \method{} receives the validation-fitted affine correction,
    shown separately from its raw output.}
    \label{tab:baselinefull}
    \small
    \begin{tabular}{llrrrrr}
        \toprule
        Domain & Method & $N$ & PSNR (dB)$\uparrow$ & SSIM$\uparrow$ & LPIPS$\downarrow$ & FID$\downarrow$ \\
        \midrule
        FLIR & PID & 889 & 15.6392 & 0.4687 & 0.5263 & 205.7114 \\
              & F-ViTA & 889 & 15.6772 & \textbf{0.5454} & 0.5269 & 180.0454 \\
              & DiffV2IR & 889 & 14.9488 & 0.5200 & 0.5158 & 155.6798 \\
              & Pix2Pix & 889 & \textbf{17.1777} & 0.5373 & 0.5685 & 291.5685 \\
             & \method{} (raw) & 889 & 15.7669 & 0.5134 & 0.4850 & \textbf{57.5063} \\
             & \method{} (calibrated) & 889 & 15.7842 & 0.5107 & \textbf{0.4847} & 57.6483 \\
        \midrule
        KAIST & PID & 2,000 & \textbf{27.6881} & \textbf{0.8534} & \textbf{0.3498} & 108.2238 \\
               & F-ViTA & 2,000 & 17.9407 & 0.6828 & 0.3938 & 135.3670 \\
               & Pix2Pix & 2,000 & 21.4719 & 0.7766 & 0.4331 & 145.5682 \\
               & IRFormer & 2,000 & 23.6029 & 0.8201 & 0.4341 & 227.3916 \\
              & \method{} (raw) & 2,000 & 12.2829 & 0.5421 & 0.4745 & 63.1372 \\
              & \method{} (calibrated) & 2,000 & 20.5222 & 0.7393 & 0.4198 & \textbf{49.5018} \\
        \bottomrule
    \end{tabular}
\end{table*}

\paragraph{FLIR.}
Both versions of \method{} achieve lower FID and LPIPS than every
baseline. The raw output has the lowest FID (57.51), compared with
155.68 for DiffV2IR, the closest baseline. Calibration changes LPIPS
only slightly, from 0.4850 to 0.4847. Pix2Pix leads in PSNR and
F-ViTA in SSIM.

\paragraph{KAIST.}
PID leads on all three paired metrics. Its PSNR of 27.69 dB exceeds
the 20.52 dB of calibrated \method{}. The FID ranking reverses:
raw \method{} already scores 63.14 against PID's 108.22, and
calibration lowers FID further to 49.50. The distributional advantage
therefore precedes intensity correction (\paperref{Table}{tab:baselinefull}).

\begin{figure*}[!t]
    \centering
    \includegraphics[width=\textwidth]{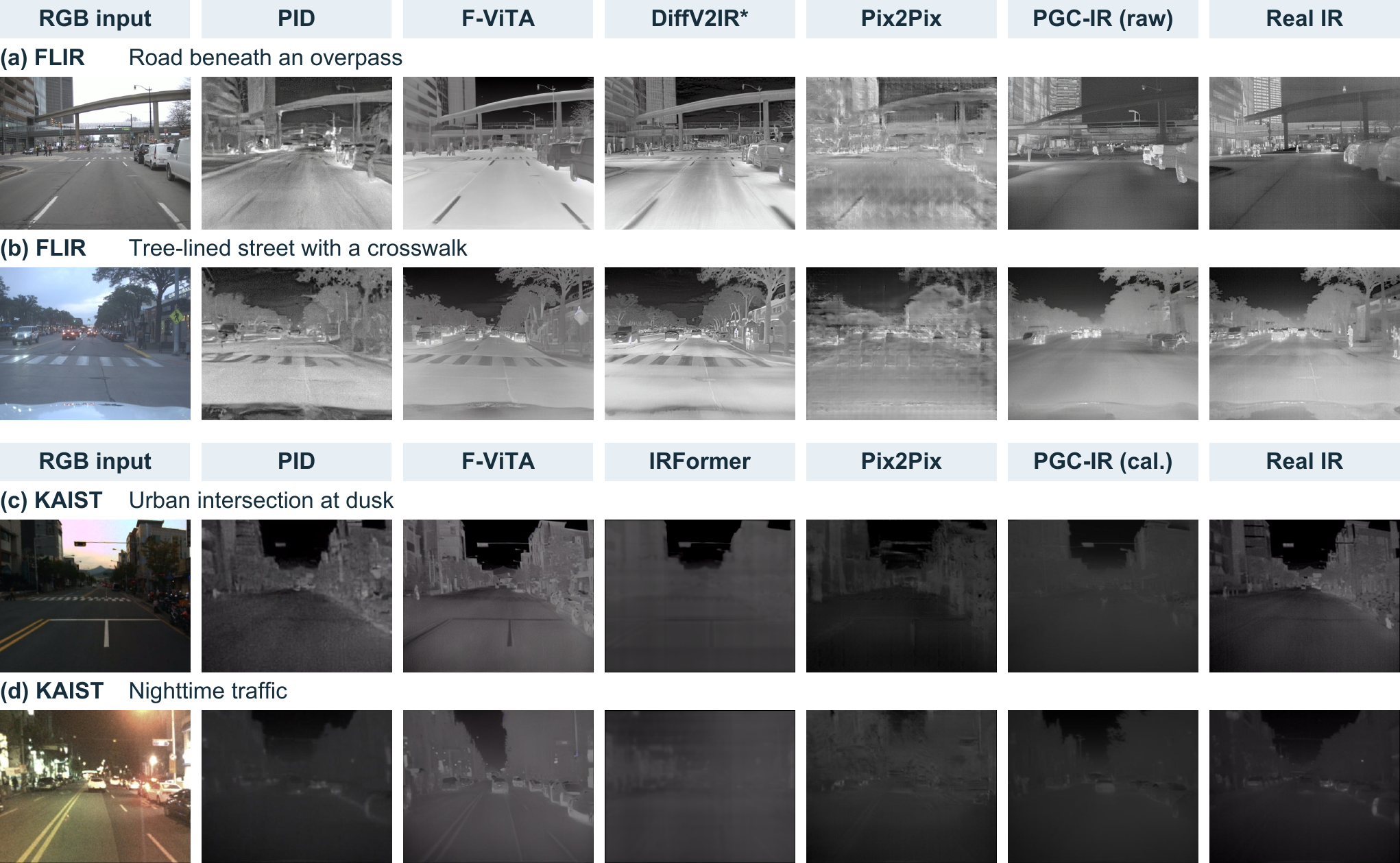}
    \caption{RGB-to-IR translation on FLIR and KAIST. Each row shows
    the same RGB input and real IR reference for all methods.
    PGC-IR is shown raw for FLIR and calibrated for KAIST. Displays use a
    common $384\times480$ geometry without per-image tone adjustment.
    The asterisk marks DiffV2IR's $384\times448$ native output before resizing.}
    \label{fig:maincomp}
\end{figure*}

\begin{table*}[t]
    \centering
    \caption{Resource-accounted controller adaptation.  GPU-hours are
    train-only times calculated from repeated steady-state measurements; historical
    end-to-end time also includes startup, validation, and checkpoint I/O.}
    \label{tab:resource}
    \small
    \resizebox{\textwidth}{!}{%
    \begin{tabular}{lrrrrrr}
        \toprule
        Domain & Train pairs & Steps/epoch & sec/step & Peak VRAM & Train-only h/epoch & Historical end-to-end \\
        \midrule
        FLIR  & 7,546  & 3,773  & $1.033\pm0.009$ & 45.17 GiB & 1.08 & Not fully recorded \\
        KAIST & 20,000 & 10,000 & $0.989\pm0.008$ & 45.70 GiB & 2.75 & 47.30 h \\
        \bottomrule
    \end{tabular}}

    \vspace{0.6em}
    \begin{tabular}{lrr}
        \toprule
        Quantity & Value & Relative size \\
        \midrule
        Optimized controller parameters & 20,177,984 & 0.576\% of checkpoint state \\
        Full self-contained checkpoint & 13.204 GiB & $1\times$ \\
        Extracted FP32 controller artifact & 77.3 MiB & $175\times$ smaller \\
        \bottomrule
    \end{tabular}
\end{table*}

\paragraph{Scene structure and contrast.}
The FLIR examples in \paperref{Figure}{fig:maincomp} illustrate how
visible contrast changes in infrared. Beneath the overpass in (a),
PID, F-ViTA, and DiffV2IR render the pavement brighter than the IR
reference. \method{} more closely matches the dark road surface.
In (b), the crosswalk stripes stand out in RGB but nearly disappear
in real IR. \method{} reproduces this reduction in contrast, whereas
the stripes remain prominent in the three diffusion baselines.
On KAIST, the calibrated images retain the building silhouettes in
(c) and the dark road in (d). PID resolves the vehicles at the
right curb in (d) more clearly.

\subsection{Storage and Adaptation Cost}

\paragraph{Storage per domain.}
With the shared SDXL weights in place, a new controller requires
77.3 MiB, a $175\times$ reduction relative to a self-contained
checkpoint (\paperref{Table}{tab:resource}). The optimized parameters
account for 0.576\% of the full serialized state. We compared each
reloaded tensor with its extracted value. For the NTeV ablation
checkpoint we also verified that reloading the controller with
the shared backbone and matching configuration reproduced inference
on a fixed sample.

\paragraph{Time and memory.}
We measured each domain three times on one RTX 3090 with 48 GiB of
platform-visible memory, using ten warm-up batches and 100 timed
steps per repetition. On KAIST, evaluating NTeV every fourth step
increased mean step time by 7.1\% and the highest observed memory
use by 6.76 GiB relative to the window before physical supervision
began. The frozen teacher thus adds computation and activation
memory even though the optimizer updates only the controller.

Step times were similar across domains. Waiting for batches took
9.56 ms on FLIR and 8.77 ms on KAIST, below 1\% of step time in
both cases. The difference in epoch duration follows mainly from
the number of batches: at batch size two, KAIST requires 10,000
updates per epoch compared with 3,773 for FLIR. Total training
time also depends on the number of epochs and on whether validation
and checkpoint I/O are included (\paperref{Table}{tab:costscope}).

\begin{figure*}[!t]
    \centering
    \includegraphics[width=0.88\textwidth]{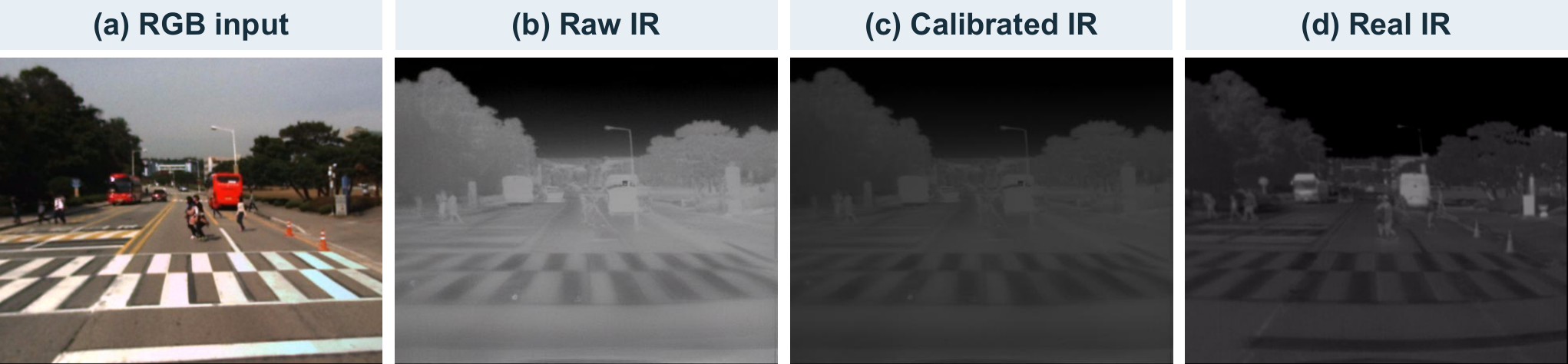}
    \caption{KAIST intensity calibration on a held-out crosswalk scene.
    Panels (b) and (c) are the same generation before and after the
    validation-fitted affine transform. The transform reduces the raw
    image's brightness bias without moving image structures. All IR
    panels share the same display range.}
    \label{fig:kaistcal}
\end{figure*}

\subsection{Contribution of NTeV Supervision}
\label{sec:ntevablation}

\paragraph{Controlled adaptation.}
To isolate the contribution of physical supervision, we start both
runs from the same pretrained controller. We draw a deterministic
source-stratified subset of 755 pairs (approximately 10\% of the 7,546 FLIR
training pairs). Both runs use the same ordering seed, prompt,
and paired transforms. We train once per condition for five subset
epochs (1,890 updates) at batch size two, $352\times448$ resolution,
and learning rate $2\times10^{-6}$. We disable validation and
training-image logging and evaluate the predetermined final
checkpoints at CFG 1 with 50 sampling steps and seed 23. From the
889 FLIR test pairs we select the same 89 for both conditions by
taking the lowest SHA-256 hashes of \texttt{23:filename}. The subset
contains 40 pairs prefixed \texttt{FLIR\_} and 49 prefixed
\texttt{FLIR\_v1\_}.

The ON run enables reconstruction and teacher-response matching
together with $\kappa_1=\kappa_2=20$ and
$\lambda_{\mathrm{phy}}=0.008$ every fourth step, starting at step
200 with an 800-step warm-up. OFF sets the physical weights to zero.
Neither run uses ROI weighting or edge supervision. When the
reconstruction term became non-finite on two ON batches, training
continued with the diffusion loss alone for those batches.

\begin{table}[t]
    \centering
    \caption{Controlled low-data NTeV ablation:
    755 training pairs, 1,890 optimizer steps per condition, 89 fixed test
    pairs, and one training run per condition.  ON/OFF scores use the same
    inputs, inference settings, and predetermined endpoint rule.}
    \label{tab:ntev}
    \resizebox{\columnwidth}{!}{%
    \begin{tabular}{lrrrr}
        \toprule
        Condition & PSNR$\uparrow$ & SSIM$\uparrow$ & LPIPS$\downarrow$ & FID$\downarrow$ \\
        \midrule
        OFF, raw & 12.3751 & 0.4515 & 0.6124 & 222.1494 \\
        ON, raw  & \textbf{12.8167} & \textbf{0.4654} & \textbf{0.5939} & \textbf{192.5264} \\
        OFF, calibrated & 12.3922 & 0.4499 & 0.6117 & 221.6152 \\
        ON, calibrated & 12.8475 & 0.4638 & 0.5933 & 192.9760 \\
        \midrule
        Raw ON$-$OFF & $+0.4416$ & $+0.0139$ & $-0.0185$ & $-29.6231$ \\
        \bottomrule
    \end{tabular}}
\end{table}

\paragraph{Effect before and after calibration.}
Enabling both physical terms improves all four metrics before
intensity correction (\paperref{Table}{tab:ntev}). Applying the same
frozen FLIR mapping to both conditions preserves this advantage.

\paragraph{Variation across images.}
NTeV improves PSNR on 69/89 pairs, SSIM on 67/89, and LPIPS on
87/89. We resample the 89 filenames with replacement, keeping ON
and OFF paired (100,000 replicates, seed 23). For each replicate,
we compute PSNR from the mean squared error in each condition
before subtraction and average the paired differences for SSIM
and LPIPS. The 95\% percentile intervals for raw ON minus OFF
are $[0.3247,0.5619]$ for PSNR,
$[0.0092,0.0184]$ for SSIM, and $[-0.0210,-0.0161]$ for LPIPS.
All three intervals exclude zero across the combined subset.
Within the 40-pair \texttt{FLIR\_} stratum, the SSIM interval
includes zero. These intervals reflect variation
across images for the two fitted models. A single run per condition
cannot quantify variation across training seeds. We report FID
at the set level, outside the paired bootstrap.

\subsection{Domain-Specific Calibration}

\paragraph{Within-domain correction.}
Holding the generated images fixed isolates the contribution of
the affine mapping (\paperref{Table}{tab:fulltest}). On KAIST it improves
all four metrics and raises PSNR by 8.24 dB. \paperref{Figure}{fig:kaistcal}
shows the change on a single frame: the pavement darkens while the
vehicles and road markings stay in place. A substantial part of the
KAIST error can therefore be corrected without altering geometry.
On FLIR the fitted mapping is close to the identity. The changes
are small, with slightly worse SSIM and FID.

\begin{table}[!ht]
    \centering
    \caption{Full-test results for \method.  $\uparrow$/$\downarrow$
    indicate the preferred direction.  Test counts are FLIR 889, KAIST 2,000,
    and CAMEL 100.  CAMEL is exploratory.  Bold compares raw and calibrated
    output within a domain, not against external models.}
    \label{tab:fulltest}
    \resizebox{\columnwidth}{!}{%
    \begin{tabular}{llrrrr}
        \toprule
        Domain & Output & PSNR (dB)$\uparrow$ & SSIM$\uparrow$ & LPIPS$\downarrow$ & FID$\downarrow$ \\
        \midrule
        FLIR  & Raw        & 15.7669 & \textbf{0.5134} & 0.4850 & \textbf{57.5063} \\
              & Calibrated & \textbf{15.7842} & 0.5107 & \textbf{0.4847} & 57.6483 \\
        \midrule
        KAIST & Raw        & 12.2829 & 0.5421 & 0.4745 & 63.1372 \\
              & Calibrated & \textbf{20.5222} & \textbf{0.7393} & \textbf{0.4198} & \textbf{49.5018} \\
        \midrule
        CAMEL & Raw        & 12.0409 & 0.3691 & 0.5689 & 187.6742 \\
        \bottomrule
    \end{tabular}}
\end{table}

\paragraph{Transfer across domains.}
We swap the two mappings on 100 held-out test pairs per target
domain (\paperref{Table}{tab:crosscal}). On FLIR, the KAIST mapping
reduces PSNR from 15.49 to 8.93 dB. On KAIST, the FLIR mapping
reduces PSNR from 12.10 to 11.79 dB, whereas the KAIST mapping
raises it to 20.38 dB. Each domain's own mapping gives the highest
PSNR of the three settings tested.

\begin{table}[!ht]
    \centering
    \caption{Calibration transfer on 100 test pairs per target domain.
    Compare FID within each 100-pair subset; the full-test scores
    in \paperref{Table}{tab:fulltest} use larger samples.}
    \label{tab:crosscal}
    \resizebox{\columnwidth}{!}{%
    \begin{tabular}{llrrrr}
        \toprule
        Target & Calibrator & PSNR & SSIM & LPIPS & FID \\
        \midrule
        FLIR & None & 15.4891 & 0.5040 & 0.4914 & 125.9271 \\
             & FLIR & 15.5136 & 0.5013 & 0.4911 & 126.0318 \\
             & KAIST & 8.9329 & 0.4587 & 0.5570 & 138.1218 \\
        \midrule
        KAIST & None & 12.1001 & 0.5325 & 0.4791 & 121.4392 \\
              & KAIST & 20.3835 & 0.7370 & 0.4217 & 107.3145 \\
              & FLIR & 11.7910 & 0.5211 & 0.4812 & 122.9437 \\
        \bottomrule
    \end{tabular}}
\end{table}

\subsection{Guidance and Sampling Variability}

\paragraph{Guidance selection.}
Stronger guidance reduces fidelity more sharply on FLIR than on
KAIST (\paperref{Figure}{fig:cfgsweep}). On FLIR, PSNR falls from 15.23 dB
at CFG 1 to 12.69 dB at CFG 7.5, and both SSIM and LPIPS worsen at
each step. On KAIST, PSNR varies by less than 0.04 dB from CFG 1
to 3. The rank sum over the three metrics selects CFG 1 and 2
for confirmation on both domains. On the 100-pair validation sets,
all three metrics favor CFG 1 on FLIR and CFG 2 on KAIST.
Raising CFG from 1 to 2 reduces FLIR PSNR from 15.86 to 15.58 dB
and increases KAIST PSNR from 12.14 to 12.19 dB.

\begin{figure*}[!t]
    \centering
    \includegraphics[width=\textwidth]{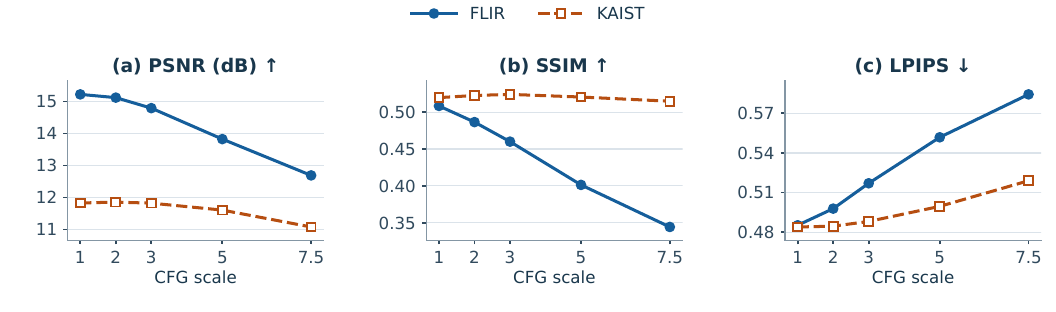}
    \caption{Sensitivity to classifier-free guidance (CFG) before intensity
    calibration. Each point summarizes the same 20 validation pairs
    within a domain. The separate 100-pair comparison of CFG 1 and 2
    determines the scale used at test time.}
    \label{fig:cfgsweep}
\end{figure*}

\begin{table*}[!t]
    \centering
    \caption{Guidance sensitivity on 100 annotated FLIR-v1 validation pairs.
    A frozen real-IR detector is used for every condition.  Real-IR
    mAP$_{50:95}$ on these same images is 0.48531.}
    \label{tab:cfgdet}
    \small
    \begin{tabular}{rrrrrrrr}
        \toprule
        CFG & PSNR$\uparrow$ & SSIM$\uparrow$ & LPIPS$\downarrow$ & FID$\downarrow$ & mAP$_{50:95}\uparrow$ & mAP$_{50}\uparrow$ & Recall$\uparrow$ \\
        \midrule
        1   & 14.5833 & 0.4320 & 0.5144 & 131.5925 & 0.07561 & 0.17700 & 0.17463 \\
        2   & 14.3571 & 0.4041 & 0.5273 & 132.8808 & 0.07537 & 0.18008 & 0.15213 \\
        3   & 13.9870 & 0.3716 & 0.5447 & 138.1246 & 0.06627 & 0.14777 & 0.12796 \\
        5   & 13.1181 & 0.3045 & 0.5799 & 151.4013 & 0.05842 & 0.13006 & 0.12151 \\
        7.5 & 12.0950 & 0.2360 & 0.6115 & 168.1028 & 0.04367 & 0.09629 & 0.07755 \\
        \bottomrule
    \end{tabular}
\end{table*}

\paragraph{Guidance and detection.}
We test whether stronger guidance improves detection at the expense
of pixel fidelity on a separate set of 100 annotated FLIR-v1
validation pairs. Only CFG varies. We hold the generator, prompt,
50-step sampler, seed 23, and real-IR-trained detector fixed.

Both PSNR and mAP$_{50:95}$ peak at CFG 1
(\paperref{Table}{tab:cfgdet}). Raising CFG to 7.5 reduces PSNR by
2.4883 dB and mAP$_{50:95}$ by approximately 42.2\%. CFG 2 gives
a slightly higher mAP$_{50}$ but lower recall and mAP$_{50:95}$.
On this subset stronger guidance offers no compensating gain
across the full range of detection thresholds.

\paragraph{Initial noise.}
We repeat inference on the same 100 validation images at CFG 1,
varying only the initial noise seed (23, 42, 3407). Across the three
runs, PSNR is $14.4924\pm0.1794$ dB, SSIM $0.4408\pm0.0082$,
LPIPS $0.5131\pm0.0020$, and frozen-detector mAP$_{50:95}$
$0.07438\pm0.00172$ (mean $\pm$ sample standard deviation).
Although these aggregate scores vary little, outputs from different
seeds have a mean pairwise PSNR of 16.96 dB and a mean per-pixel
standard deviation of 0.09239 on $[0,1]$. This variation describes
sampling from one trained model, not uncertainty across training runs.

\subsection{Object Recovery in Generated IR}

\paragraph{Detector protocol.}
We use aligned FLIR-v1 annotations for people, bicycles, and cars.
The annotated subset contains 4,372 training, 257 validation, and
513 test images per modality. We initialize two YOLOv8s detectors
from COCO \cite{coco} weights and fine-tune one on real IR and one on RGB.
Each trains for 30 epochs at input size 640 with batch size 64
and seed 23. We select weights on the corresponding real validation
images and freeze both detectors.

\paragraph{Detection with fixed weights.}
At an input scale of 480 pixels, the frozen real-IR detector scores
0.4670 mAP$_{50:95}$ on real IR, 0.0770 on raw translations and
0.0776 after calibration (\paperref{Table}{tab:det}). The two generated
versions retain 16.50\% and 16.63\% of real-IR performance,
respectively. Both score below direct RGB and grayscale RGB.

\begin{table}[t]
    \centering
    \caption{Frozen real-IR detector on 513 annotated FLIR test
    images. Retention is mAP$_{50:95}$ relative to real IR.}
    \label{tab:det}
    \small
    \begin{tabular}{lrrr}
        \toprule
        Input domain & mAP$_{50:95}$ & mAP$_{50}$ & Retention \\
        \midrule
        Real IR & 0.4670 & 0.8229 & 100.00\% \\
        RGB & 0.2166 & 0.4822 & 46.37\% \\
        Grayscale RGB & 0.2188 & 0.4924 & 46.85\% \\
        Generated raw & 0.0770 & 0.1698 & 16.50\% \\
        Generated calibrated & 0.0776 & 0.1713 & 16.63\% \\
        \bottomrule
    \end{tabular}
\end{table}

\begin{figure*}[!t]
    \centering
    \includegraphics[width=0.83\textwidth]{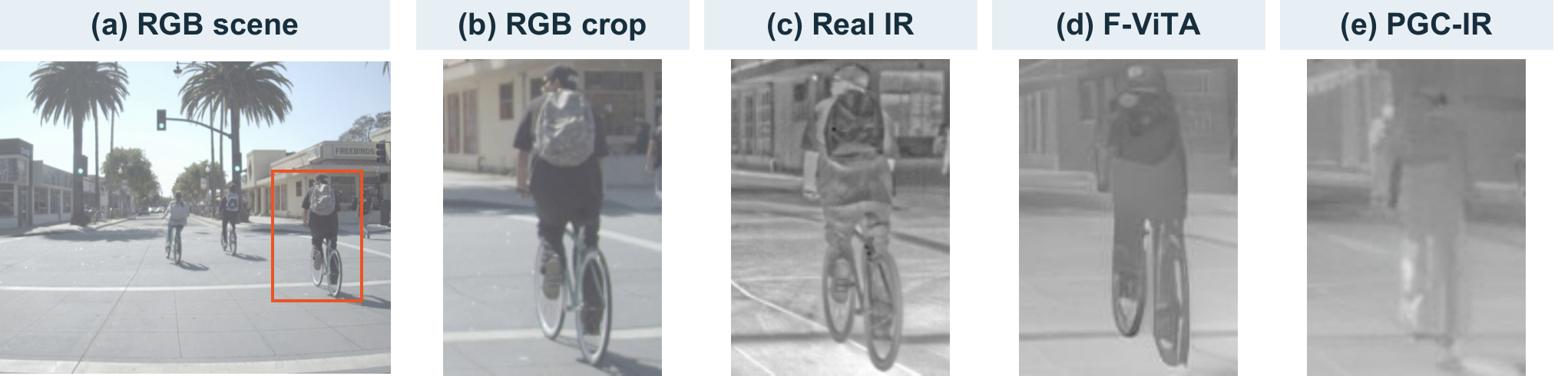}
    \caption{FLIR failure case: loss of bicycle structure at a daylight
    junction. The marked region in (a) is cropped at identical
    coordinates for (b)--(e). The real IR and F-ViTA crops show a
    recognizable wheel; the raw PGC-IR crop keeps the person-like
    silhouette but loses the wheel outline.}
    \label{fig:structurefailure}
\end{figure*}

\paragraph{Input visibility and object size.}
A missed detection can reflect limited evidence in RGB or loss of
detail during translation. We use the RGB detector only to stratify
4,104 annotated objects by detection in real RGB and real IR.
For each input, we process detections with confidence $\geq0.25$
in descending score order. Each detection matches the unmatched
same-class annotation with highest IoU if that IoU is at least
$0.5$. Recovery is the fraction of objects in each group that the
IR detector matches in the translation.

We compute box area $A$ in the original $512\times640$ image
coordinates before detector resizing. Small objects have
$A<32^2$ pixels, medium objects $32^2\leq A<96^2$, and large
objects $A\geq96^2$. Visibility groups reflect detector responses.

At IoU 0.5, the detectors identify 2,682 objects in both modalities.
The IR detector recovers 29.46\% of these objects in raw translations,
compared with 1.66\% of those detected in real IR but missed in RGB.
Relaxing IoU to 0.3 raises recovery in the first group to 33.08\%
while the second remains below 2\%. Localization tolerance alone
therefore does not explain the gap.

Even among objects detected in both modalities, recovery rises from
9.18\% for small objects to 35.54\% for medium objects and 77.42\%
for large objects (\paperref{Table}{tab:visibility}). The low recovery
of small objects persists when the RGB detector has already located
them, motivating a closer look at local structure.

\begin{table}[t]
    \centering
    \caption{Scale-sensitive recovery among objects detectable in both real
    RGB and real IR.  Values are percentages, not mAP.}
    \label{tab:visibility}
    \small
    \begin{tabular}{lrrr}
        \toprule
        Size & Objects & Raw & Calibrated \\
        \midrule
        Small & 1,013 & 9.18\% & 8.79\% \\
        Medium & 1,421 & 35.54\% & 36.38\% \\
        Large & 248 & 77.42\% & 78.23\% \\
        \bottomrule
    \end{tabular}
\end{table}

\paragraph{Loss of local structure.}
In \paperref{Figure}{fig:structurefailure}, the bicycle outline visible
in the RGB and real IR crops is difficult to distinguish in the
translation. The surrounding street remains recognizable. This
example illustrates the distinction between preserving the scene
layout and retaining the contours of a small object.

\subsection{Small-Object Supervision Pilots}

The gap in \paperref{Table}{tab:visibility} motivates two exploratory
tests of where to emphasize small objects: in the latent loss or
at decoded image edges. Each pilot starts independently from the FLIR epoch-16
checkpoint and runs for one epoch on all 7,546 training pairs with
batch size two, learning rate $5\times10^{-7}$, and the original
NTeV settings. We compare each pilot with its starting checkpoint
on the same images. The main benchmark retains the original model.

\paragraph{Latent ROI reweighting.}
We increase the latent diffusion loss weight inside small annotated
objects and normalize by the mean spatial weight. On the 513 annotated
FLIR-v1 test images, raw PSNR rises from 14.6315 to 14.6569 dB and
LPIPS falls from 0.53315 to 0.53222. Yet recovery of small objects
detected in both real modalities falls from 93/1,013 (9.18\%) to
87/1,013 (8.59\%). The improvement in image scores thus misses the
intended gain in object recovery.

\paragraph{Edge supervision in RGB-detectable regions.}
We add a decoded-image gradient L1 loss of weight 0.05 every fourth
step, restricted to small-object ROIs detected in RGB. We screen
this change on a 128-image test subset enriched for small objects
detected in both real modalities. Raw PSNR rises from 14.6605 to
14.7067 dB, while LPIPS worsens from 0.52900 to 0.53219. Raw
recovery rises from 53/607 (8.73\%) to 54/607 (8.90\%) and
calibrated recovery from 50/607 (8.24\%) to 57/607 (9.39\%).
Both fall short of the prespecified 11\% threshold, so we stop
after screening. The different evaluation subsets (513 and 128
images) preclude a direct comparison between pilots.

\section{Discussion}
\label{sec:discussion}

\paragraph{The cost of adding a thermal domain.}
Sharing SDXL saves storage. Training cost depends on teacher
activations and update count: at similar step times, KAIST requires
over twice as many updates per epoch as FLIR (\paperref{Table}{tab:resource}).

\paragraph{Intensity correction and paired fidelity.}
FID compares distributions, so individual objects can differ
even when FID is low. On KAIST, \method{} leads on FID but PID
leads on all three paired metrics (\paperref{Table}{tab:baselinefull})
and resolves the curbside vehicles in \panelref{fig:maincomp}{d}
more clearly.

\paragraph{Why guidance and intensity correction differ.}
Both guidance branches see the same RGB image. Increasing CFG
amplifies the difference between the thermal and empty prompts
in \equationref{eq:cfg}. One possible explanation for the 2.53 dB drop
from CFG 1 to 7.5 on the FLIR validation sweep
(\paperref{Figure}{fig:cfgsweep}) is that stronger text guidance favors
generic thermal appearance over scene-specific detail.

On KAIST, the two leading scales differ by only 0.05 dB on the
confirmation set. Correcting the decoded intensities raises full-test
PSNR by 8.24 dB. The pavement in \paperref{Figure}{fig:kaistcal} darkens
without shifting the road markings, as expected from
\equationref{eq:contrast}. On FLIR the fitted correction changes PSNR
by just 0.02 dB, and transferring the KAIST mapping reduces it
(\paperref{Table}{tab:crosscal}).

\paragraph{Local structure and object recovery.}
The missing wheel in \paperref{Figure}{fig:structurefailure} illustrates
a failure that intensity correction cannot repair. Detector mAP
barely changes after calibration (\paperref{Table}{tab:det}). Even
reweighting small regions during training improves PSNR slightly
while reducing small-object recovery.

TransFM's frequency guidance \cite{transfm} and DFSMamba's spatial
processing \cite{dfsmamba} could help preserve visible contours.
For thermal states ambiguous in RGB, AV2T-Gen \cite{av2tgen} uses
temporal and environmental observations.

\paragraph{Scope of evaluation.}
The benchmark measures adaptation on held-out frames. Overlap with
pretraining data or the training sets of released models remains
unverified, as does the influence of exploratory test comparisons
on checkpoint selection. The detection study measures recovery with
one detector family. Training detectors on synthetic IR is a separate
direction for future work.

\section{Conclusion}
\label{sec:conclusion}

With SDXL frozen, each domain adds 77.3 MiB of controller weights.
NTeV improved raw PSNR by 0.44 dB in the low-data FLIR study.
Intensity correction added 8.24 dB on KAIST but little on FLIR.
\method{} achieved the lowest FID on both test sets, while PID led
on all three paired metrics on KAIST. The FLIR detection results
point to a remaining challenge: preserving small structures that
are visible in RGB but disappear during translation.

{\fontsize{8.5}{9.6}\selectfont

}

\end{document}